\documentclass[10pt,twocolumn,letterpaper]{article}

\usepackage{wacv}

\usepackage{multirow}
\usepackage{makecell}
\usepackage[accsupp]{axessibility}  

\definecolor{wacvblue}{rgb}{0.21,0.49,0.74}
\usepackage[pagebackref,breaklinks,colorlinks,allcolors=wacvblue]{hyperref}

\def\confName{WACV}
\def\confYear{2027}

\title{SDFer: A Feed Forward Signed Distance Function Model}

\author{Vikram Anantha \qquad Seth Isaacson \qquad Ram Vasudevan\\
ROAHM Lab, University of Michigan Robotics
}

\begin{document}
\maketitle


\begin{abstract}
Recovering accurate 3D geometry in real-time is essential for scene understanding in computer vision and robotics.
A Signed Distance Function (SDF) represents a surface implicitly by mapping each point in space to its distance to the nearest surface.
Existing methods to construct an SDF are either optimization-based, requiring minutes per surface to converge to an accurate representation, or single-image feed-forward models that generate point clouds, NeRFs, or meshes, which must be post-processed into an SDF. 
This paper presents SDFer, a feed-forward model which takes one RGB image of an object and returns a continuous Truncated SDF (TSDF) in less than a second. 
Rather than relying on a rendering loss, SDFer is supervised directly in 3D.
It regresses the truncated ground-truth signed distance, regularized by an Eikonal term that keeps the field's gradient at unit norm near the surface and a normal term that aligns this gradient with the ground-truth surface normal. 
To ensure the model is fast, SDFer uses a single vision encoder and transformer to generate a latent triplane and an MLP to project a bilinear interpolation of the triplane into a TSDF value.
Experiments illustrate that SDFer is more accurate than existing single-image feed-forward models, and both faster and more accurate than per-scene optimization methods given a single view.
\end{abstract}

\begin{figure}[t]
\centering
\includegraphics[width=\columnwidth]{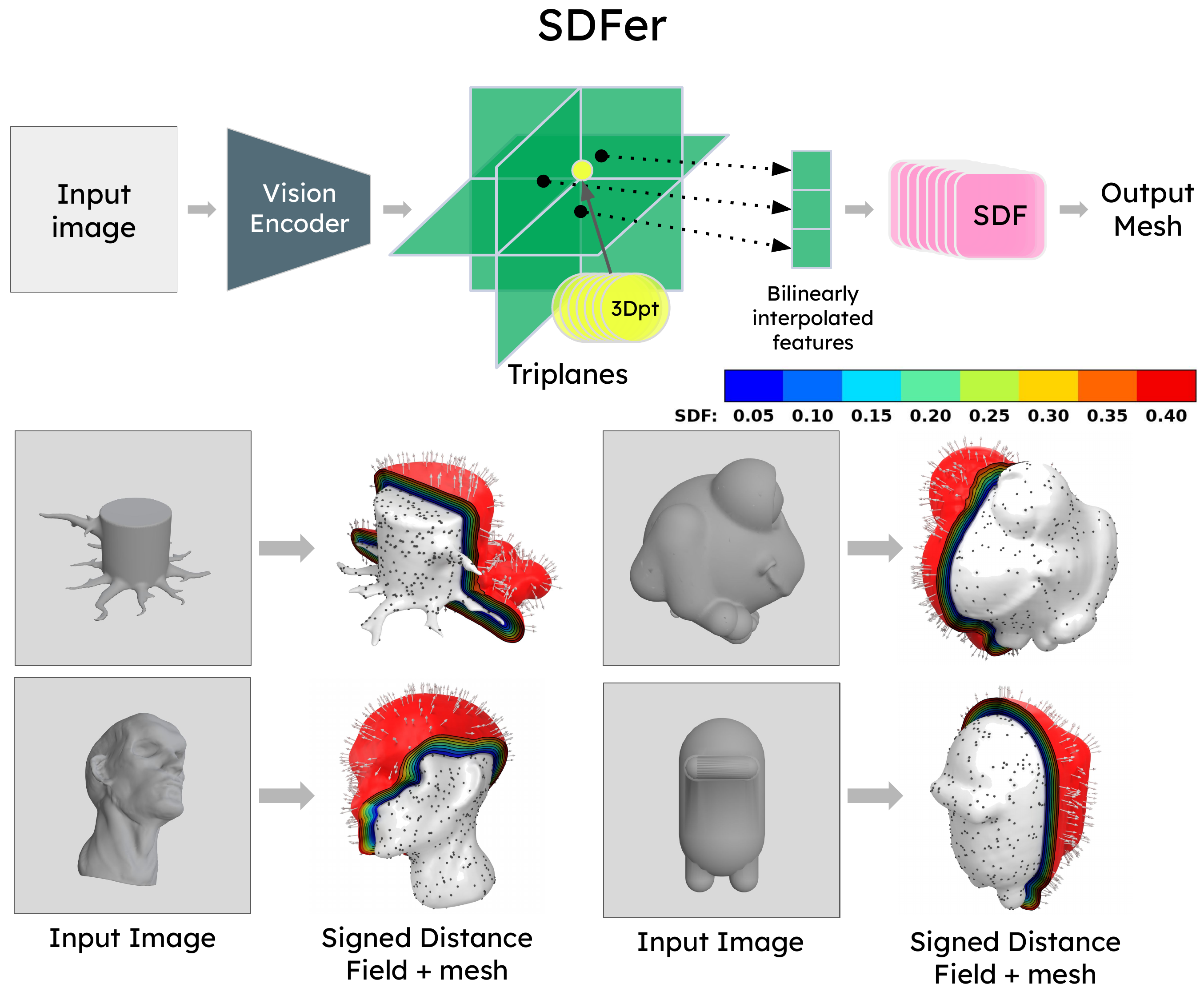}        
\caption{Overview of SDFer. A single RGB image is encoded once into a triplane representation; a 3D point is interpolated from the triplane and decoded to the SDF.}
\label{fig:overview}
\end{figure}

\section{Introduction}

In computer vision and robotics, generating a 3D structure that accurately describes the surface of an object or scene is important for scene understanding and manipulation. 
For example, a robot moving through an environment should always know its distance to an object's surface to avoid collisions. 
Common scene representations include point clouds, NeRFs~\cite{mildenhall2020nerf}, Gaussian splats~\cite{kerbl20233dgs}, or meshes.
Although these methods generate visually appealing representations, they do not provide accurate, queryable distance-to-surface information. 

A Signed Distance Function (SDF) provides this distance information directly. 
At every point in space, it returns the distance to the nearest surface (negative inside, positive outside, and the zero level set is the surface), whose gradient is the surface normal. 
This is useful for tasks like collision avoidance  or object manipulation ~\cite{ratliff2009chomp,ortiz2022isdf,liu2022redsdf}, because at any given point the SDF can quickly be evaluated to a scalar distance. 

Existing methods struggle to rapidly produce accurate signed distance functions. 
Models that produce accurate SDFs from images ~\cite{wang2021neus, li2023neuralangelo, fu2022geoneus, benshabat2022digs} fit a network per scene over thousands of iterations and take minutes to hours on a single object. 
Feed-forward models avoid per-scene optimization, but mostly do not output an SDF. Earlier networks that that do, such as DISN~\cite{xu2019disn}, were trained on 13 ShapeNet categories, while the large reconstruction models trained on today's datasets~\cite{hong2024lrm, tochilkin2024triposr} are supervised through rendering.
To address the limitations of existing approaches, this paper presents SDFer, a single-image feed-forward reconstruction backbone that outputs a continuous TSDF in under a second. 
The contributions of this paper are as follows:
\begin{itemize}
    \item A feed-forward model that maps one uncalibrated RGB image to a structured latent triplane representation in $0.115$\,s of inference, then supports decoding over 32,000 SDF queries in a millisecond.
    \item A supervision recipe for adapting the latent space of feedforward rendering models to SDF prediction.
\end{itemize}
The utility of the proposed approach is demonstrated by applying it to accurately estimate surface geometry given no depth information.

\section{Related work}

This section summarizes the relevant literature in both single-view and multi-view neural reconstruction.

\subsection{Per-scene neural surfaces}
NeRF~\cite{mildenhall2020nerf} and 3D Gaussian Splatting~\cite{kerbl20233dgs} fit a volumetric representation to a set of posed images and represent the foundation of many modern techniques for novel view synthesis.
While it is possible to extract surfaces from these representations \cite{guedon2024sugar, tang2023nerf2mesh, huang20242dgs}, they do not natively encode surfaces or SDF values.
NeuS~\cite{wang2021neus} and VolSDF~\cite{yariv2021volsdf} address this by parameterizing the volume with an SDF and rendering through it, so the zero level set becomes a surface. Neuralangelo~\cite{li2023neuralangelo} added multi-resolution hash encodings and, relevant to us, numerical gradients for the higher-order derivatives. Geo-Neus~\cite{fu2022geoneus} anchors the zero level set to sparse SfM points. DiGS~\cite{benshabat2022digs} regularizes the field divergence. All of these optimize per scene at test-time and assume known camera poses. In our benchmark, given the same single view and up to 10k iterations, they still lose to a feed-forward model on accuracy (Table~\ref{tab:gso50_single}).

\subsection{Feed-forward multi-view reconstruction}
DUSt3R~\cite{wang2024dust3r} showed that a transformer can regress a pair of unposed images directly to two overlapping point maps, bypassing calibration and the traditional multi-view stereo pipeline. MASt3R~\cite{leroy2024mast3r} extended this with a local-feature matching head and metric-scale regression. VGGT~\cite{wang2025vggt} generalized this to any number of views with an alternating-attention transformer, predicting per-view depth, a per-view point map in one camera frame, and camera parameters in about one second. $\pi^3$~\cite{wang2025pi3} removes the anchor-view assumption, and Depth Anything 3~\cite{lin2025da3} keeps a similar architecture but predicts only depth and rays while deriving the rest. Earlier generalizable NeRFs, pixelNeRF~\cite{yu2021pixelnerf}, MVSNeRF~\cite{chen2021mvsnerf}, IBRNet~\cite{wang2021ibrnet} perform image-based rendering from sparse posed views in one pass. None of these produce an SDF; they produce point maps, depth, or radiance fields, and turning any of those into a distance field requires a post-processing step with its own error. Fus3D~\cite{fink2026fus3d} is the exception and the closest work to ours: it cross-attends from VGGT image patches to a $16^3$ grid of learned voxel queries and decodes a dense $64^3$ SDF. It is object-centric and multi-view, and from a single view its F-score is under half of SDFer's (Table~\ref{tab:gso50_single}).

\subsection{Feed-forward object reconstruction and generation}
Early single-image implicit models condition an MLP on features of the input image. Occupancy Networks~\cite{mescheder2019occnet} and IM-NET~\cite{chen2019imnet} predict occupancy from a global image feature, and DISN~\cite{xu2019disn} regresses a signed distance from global features and local features projected through an estimated camera. These models were trained and evaluated on a limited number of ShapeNet categories.
LRM~\cite{hong2024lrm} introduced a method for feedforward single-view reconstruction that produces a triplane representation, which is then decoded and rendered using NeRF supervision. TripoSR~\cite{tochilkin2024triposr} optimized the model by dropping the camera conditioning and adding a mask loss. SF3D~\cite{boss2025sf3d}, MeshLRM~\cite{wei2024meshlrm}, and InstantMesh~\cite{xu2024instantmesh} extend the family, all of which are rendering-supervised. While these methods train to optimize a rendering loss, a separate line of work regresses geometry directly. TripoSG~\cite{li2025triposg}, Direct3D~\cite{wu2024direct3d}, Hunyuan3D 2.1~\cite{hunyuan3d2025v21}, CLAY~\cite{zhang2024clay}, and 3DShape2VecSet~\cite{zhang20233dshape2vecset} are latent generative models on vector-set or triplane VAEs, and their VAEs are trained on SDF or occupancy rather than pixels. TRELLIS~\cite{xiang2025trellis} emits a per-vertex SDF for FlexiCubes but remains rendering-supervised; it is generative and takes about 10\,s per object. SAM 3D~\cite{sam3d2025} uses two flow-matching stages to first generate a coarse voxel shape and layout (rotation, translation, scale), then refines it. Separate decoders produce a mesh or Gaussians. Unlike these ShapeNet-trained models, SDFer adapts a large reconstruction model trained on Objaverse-scale data; to our knowledge, no prior method regresses an SDF directly from a single image with a feed-forward triplane transformer. Our final loss, chosen through ablation, combines SDF regression with Eikonal and normal terms, similar to the objective used by TripoSG~\cite{li2025triposg}.

\section{Method}

Given a single RGB image $I$ of an object, the goal of this paper is to construct a function $f_\theta(q; I)$ that maps any query point $q \in \mathcal{W}$ to its truncated signed distance to the object's surface.
In particular, we do so in one forward pass and without camera intrinsics or extrinsics given in the input. 
The object is normalized so its longest bounding-box extent is 1 and its centroid is the origin. Queries live in the cube $\mathcal{W} = [-0.87, 0.87]^3$ in the object frame of reference, similar to TripoSR's render cube.
Central to our method is a triplane representation that serves as a structured latent space for the reconstruction model.

\subsection{Triplane Backbone}
Triplanes~\cite{chan2022eg3d} factorize a 3D feature volume into three axis-aligned 2D planes, which are queried via bilinear interpolation and decoded by a lightweight MLP. 
This representation is able to express detail while maintaining space efficiency: memory grows as $O(N^2)$ in spatial resolution N, compared to $O(N^3)$ for dense voxel grids.

Following TripoSR~\cite{tochilkin2024triposr}, we represent the object with three axis-aligned $64{\times}64$ feature planes, each with 40 channels. 
Each query point is projected onto each plane; the features are then read from the planes, concatenated, and passed to the decoder.

\subsection{Architecture}
\label{sec:arch}
\begin{figure}[t]
\centering
\includegraphics[width=\columnwidth]{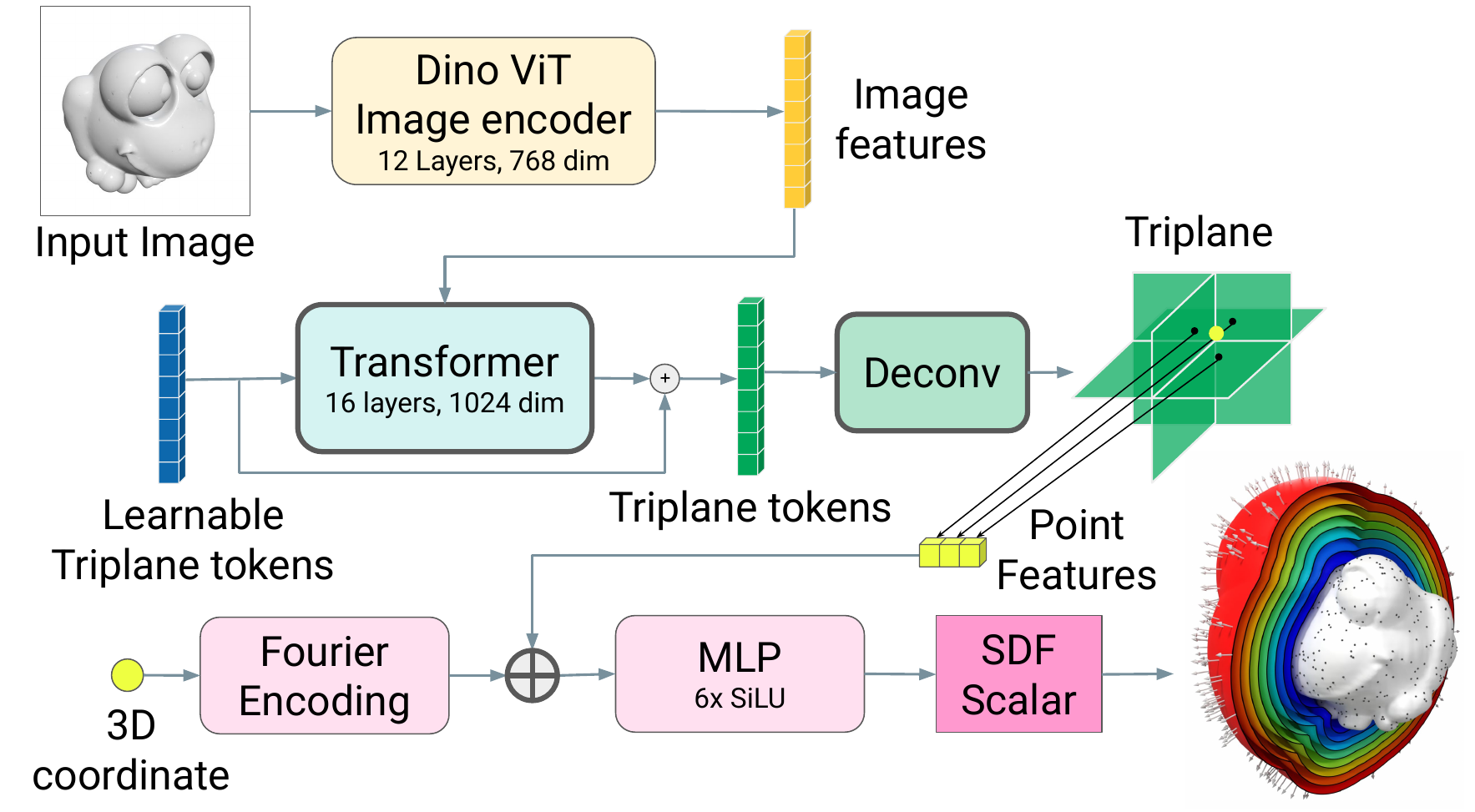}
\caption{
SDFer. 
An input image is encoded by TripoSR's frozen DINO ViT-B/16 encoder (shown in yellow); 
TripoSR's triplane transformer (LoRA on every linear layer) and its post-processor (both shown in teal) then produce 3 triplanes (shown in green). 
The triplanes are bilinearly sampled at a query point (shown in yellow-green) and its positional encoding are LayerNormed separately, concatenated, and decoded into a signed distance by an MLP with six hidden SiLU layers (shown in pink).
We show the signed distance field of the object to indicate what the scalar represents.
Thick borders mark the pretrained components we fine-tune: the transformer blocks through LoRA and the post-processor in full. 
The SDF head is trained from scratch; all other components are frozen.
}
\label{fig:arch}
\end{figure}

Figure~\ref{fig:arch} shows the full model. SDFer keeps TripoSR's~\cite{tochilkin2024triposr} DINO ViT-B/16 image encoder frozen: the $256{\times}256$ input image is resized to TripoSR's $512{\times}512$ conditioning resolution, and its tokens are computed once and cached. 
TripoSR's 16-block transformer and post-processor then map these tokens to a triplane $T \in \mathbb{R}^{3 \times 40 \times 64 \times 64}$. 
We add rank-16 LoRA adapters~\cite{hu2022lora} ($\alpha = 16$) to every linear layer of the 16 transformer blocks: the query, key, value, and output projections of both the self- and cross-attention, and the input and output projections of the GEGLU feed-forward network. 
We adapt every linear layer as in QLoRA~\cite{dettmers2023qlora}. 
The post-processor, a transposed convolution that upsamples each plane from $32{\times}32$ tokens to $64{\times}64$ with 40 channels, is trained in full.

The NeRF decoder is removed. In its place is an SDF head:
\begin{equation}
f_\theta(q) = \mathrm{MLP}\big(\,\mathrm{LN}(\mathrm{grid\_sample}(T, q)) \,\oplus
\, \mathrm{LN}(\gamma(q))\,\big),
\end{equation}
where $\oplus$ is concatenation and $\gamma$ is the positional encoding of NeRF~\cite{mildenhall2020nerf}, applied to each coordinate and concatenated with the coordinate itself:
\begin{equation}
\gamma(q) = \big(q,\ \{\sin(2^{k} q),\ \cos(2^{k} q)\}_{k=0}^{5}\big) \in \mathbb{R}^{39}.
\end{equation}
Layer Normalization is applied to the triplane features and the positional encoding separately before concatenation, since their statistics differ widely. The head is an MLP with six hidden layers of width 128 and SiLU activations, followed by a linear output layer with no output activation (about 103K parameters). TripoSR's NeRF decoder is also a SiLU MLP over the concatenated triplane features (nine hidden layers of width 64); SDFer differs in the added positional encoding, the separate normalization, and a single signed-distance output in place of density and color.

\subsection{Supervision}
\label{sec:loss}
The biggest modification from TripoSR is that SDFer is supervised on the ground-truth signed distance itself. The full loss is
\begin{equation}
\mathcal{L} = \mathcal{L}_{\mathrm{sdf}} + 10^{-3}\,\mathcal{L}_{\mathrm{eik}} + 10^{-3}\,\mathcal{L}_{\mathrm{normal}}.
\label{eq:loss}
\end{equation}

\textbf{Truncated regression.} With $s$ the ground-truth signed distance and $\delta = 0.1$,
\begin{equation}
\mathcal{L}_{\mathrm{sdf}} = \big(f_\theta(q) - \mathrm{clamp}(s, -\delta, \delta)\big)^2 .
\end{equation}
We use DeepSDF's~\cite{park2019deepsdf} truncation distance, $\delta = 0.1$.
DeepSDF clamps both the prediction and the target, so $\partial\mathcal{L}/\partial f_\theta = 0$ wherever $|f_\theta| > \delta$, and a prediction that leaves the band receives no gradient to bring it back. We found that doing so collapsed the output to a single constant, and that clamping only the target keeps a restoring gradient everywhere. DualSDF~\cite{hao2020dualsdf} also leaves the prediction unclamped, but its one-sided loss is zero once the prediction passes the band on the correct side; ours additionally pulls such predictions back to $\pm\delta$.

\textbf{Finite-difference eikonal.} A true SDF satisfies the Eikonal equation $\|\nabla f\| = 1$ almost everywhere; penalizing deviations from this condition is known as the Eikonal regularizer. IGR~\cite{gropp2020igr} enforced this with the loss $\mathbb{E}\,(\|\nabla f\| - 1)^2$, computing $\nabla f$ with autograd. 
Training on that loss means differentiating through a derivative, however \texttt{grid\_sample}, which reads our triplane, does not support that in the PyTorch version we use. So an autograd eikonal only sees the Fourier branch of the head and misses the triplane entirely.

Neuralangelo~\cite{li2023neuralangelo} ran into the same problem with hash grids and estimates the gradient numerically instead, with central finite differences:
\begin{equation}
\partial_i f(q) \approx \frac{f(q + \epsilon e_i) - f(q - \epsilon e_i)}{2\epsilon}.
\end{equation}
We anneal $\epsilon$ from $0.01$ to $0.002$ over training, both below the triplane cell size of $0.027$. On real query points, the finite-difference gradient has a median cosine similarity to the exact gradient of $0.98$ at $\epsilon = 0.01$ and $1.00$ at $0.002$.

\textbf{Normal loss.} To enforce the network's gradient direction matches that of ground truth, we  add a surface-normal loss, which penalizes based on the angle difference. On the same finite-difference gradient, for the sampled band points with $|s| < 0.05$, we compute
\begin{equation}
\mathcal{L}_{\mathrm{normal}} = 1 - \cos\big(\hat{\nabla} f_\theta(q),\; R\,n_{\mathrm{gt}}(q)\big),
\end{equation}
where $n_{\mathrm{gt}}(q) = \mathrm{sign}(s)\,\big(q - c(q)\big)/\|q - c(q)\|$ is the unit direction from the closest surface point $c(q)$ to the query, i.e., the exact gradient of the ground-truth SDF, rotated into the triplane frame by $R$. Unlike the normal of the closest face, it is well defined at edges and corners; for points on the surface, where it is undefined, we fall back to the face normal. TripoSG~\cite{li2025triposg} uses the same cosine form, and IGR~\cite{gropp2020igr} uses an $L_2$ variant.

\subsection{Data}
\label{sec:data}

We train on Objaverse~\cite{deitke2023objaverse}. A signed distance requires a closed surface, but most Objaverse meshes are not watertight. DeepSDF discards meshes with more than 2\% double-sided triangles, which we expect would bias the training data towards simpler shapes, so we instead attempt to repair them. We first merge duplicate vertices and fill holes. If the mesh is still open, we voxelize it at a resolution of 128 along its longest edge (a voxel size of about $0.008$ after normalization), fill the interior, and re-extract the surface with marching cubes, similar to Manifold~\cite{huang2018manifold}. We skip meshes with more than 500k faces and meshes the repair cannot close.

We render each object from 10 views at $256$\,px on a grey background in a roughly spherical pattern. We use the first $100{,}000$ objects sorted by UID, hold out 20\% of objects using a fixed seed, and hold out 20\% of the views of the remaining objects as unseen views, leaving $640{,}000$ training views.

For each object, we sample a single set of $32{,}768$ query points in the object frame, shared by all 10 views and fixed throughout training. We draw 75\% uniformly in the cube and 25\% near the surface by perturbing random mesh vertices with Gaussian noise ($\sigma = 0.04\times$ the cube radius). This inverts DeepSDF's near-surface-heavy sampling, because at inference the robot queries the entire cube rather than a narrow band around the surface. Because objects are thin shells, only about 2.7\% of query points fall inside an object, and 90\% of those lie within $0.02$ of the surface; we examine this imbalance in Section~\ref{sec:ablation}.

For each query point, we compute the exact signed distance and normal to the mesh, using a k-d tree to find the closest triangle. The sign comes from that triangle's normal, which can occasionally be wrong near edges and vertices; we use the same procedure to evaluate every baseline's predicted mesh.

\subsection{Training Recipe}

The head and LoRA-adapted backbone are trained jointly with AdamW~\cite{loshchilov2019adamw} (weight decay $10^{-4}$, gradient clipping at norm $1.0$). The head follows a OneCycle schedule~\cite{smith2019superconvergence} with a peak learning rate of $10^{-3}$, and the backbone uses a constant learning rate of $1.5\times10^{-4}$. We train on 4 RTX A6000 GPUs (48\,GB) with 8 views per GPU, for an effective batch size of 32 views, passing all $32{,}768$ query points of each view through the head.

\section{Experiments}

To evaluate the proposed method and compare it to the state of the art, we measure how accurately each method recovers an object's surface and signed distance function from a single image.

\subsection{Protocol}
\label{sec:protocol}

\textbf{Objects.} We evaluate on Google Scanned Objects (GSO)~\cite{downs2022gso}, high-quality scans of 1{,}030 real household items released as closed, textured meshes. GSO is a standard benchmark for single-image reconstruction~\cite{tochilkin2024triposr}, and unlike the Objaverse assets SDFer is trained on, every object is a physically realizable solid. We use the first 50 objects from a seed-42 shuffle, normalize each mesh as training data (unit longest extent, centroid at the origin), and sample query points as in Section~\ref{sec:data}. Unlike Objaverse, no GSO mesh requires voxel repair.
SDFer is trained only on Objaverse, so no GSO object is explicitly included in its training set. We cannot rule out that some baselines saw GSO objects during training, or that objects similar to those in GSO appear in the training data.

\textbf{Input.} Every method sees the same object from the same camera (azimuth $0^\circ$, elevation $30^\circ$), rendered in the format its training distribution expects. SDFer receives its untextured training-format render (Section~\ref{sec:data}); the image-based baselines receive a textured render using TRELLIS's Blender setup~\cite{xiang2025trellis}, preprocessed with each method's published procedure. Methods that accept more views are also run with them, and per-scene optimizers use ground-truth cameras rather than COLMAP. SDFer is the only image-based method whose input carries no texture. The Views column of Table~\ref{tab:gso50_multi} gives the number of images or depth maps each method received.

\textbf{Ground truth.} Every method is scored against the same $32{,}768$ stored query points per object and their untruncated ground-truth SDF, computed as in Section~\ref{sec:data}.

\textbf{Reference frames.} All metrics are computed in the normalized mesh frame. SDFer's queries are rotated into its triplane frame by the camera rotation $R$; since every input image uses the same view, $R$ is the same fixed rotation for all objects. 
TripoSR, TRELLIS, SAM~3D, Neuralangelo, and Geo-Neus output a mesh, which is mapped into the mesh frame by one rotation fixed per method and then re-normalized to unit longest extent with its centroid at the origin. TripoSR's mesh uses the same camera rotation $R$ as SDFer. For TRELLIS and SAM~3D, we score all 24 axis-aligned rotations on a few objects and fix the best one; Fus3D's output is aligned per object by the similarity transform that maps its own ground-truth export onto our ground truth, without re-normalization; DiGS's field is queried in its native frame.
SDFer needs no re-normalization because it is evaluated with the same camera it was trained with.

\textbf{Metrics.} We score both the signed distance function and the surface. For the field, every method is evaluated at the same $32{,}768$ query points, 25\% near the surface and 75\% uniform in $[-0.87, 0.87]^3$. We report the mean squared error with both prediction and ground truth clamped to $\pm0.1$ (MSE$_{\pm0.1}$). For the surface, SDFer, TripoSR, DiGS, and Neuralangelo go through marching cubes at $128^3$; Geo-Neus uses its own $512^3$ extraction, TRELLIS and SAM~3D are scored on their native meshes, and Fus3D on the mesh it extracts from its $64^3$ grid. We compare $50{,}000$ samples of the predicted and ground-truth surfaces with Chamfer-$L_2$ and F-score at $\tau = 0.01$, 1\% of the object's largest extent. We report means over objects, and medians for Chamfer distance and F-score. $N$ is the number of objects a row was evaluated on.

\textbf{Timing.} We split each method's time into two parts. $t_{\mathrm{infer}}$ is the time from image(s) to representation: for example, the TripoSR forward pass for SDFer and TripoSR + TSDF, the full generation pipeline for TRELLIS and SAM~3D, and the full fit at the given iteration budget for the per-scene optimizers. $t_{\mathrm{total}}$ adds the time to obtain signed distances at all $32{,}768$ query points: for example, a triplane lookup and MLP forward pass for SDFer, or the exact k-d-tree distance query on the predicted mesh for the mesh-based methods. We make this split to draw a distinction between creating a latent representation and later using it. Times are median seconds per object, measured on Objaverse objects with each method running alone on one otherwise idle RTX PRO 6000 Blackwell GPU. Each timed region is bracketed by CUDA synchronization and measured with a wall clock, and model loading is excluded. SDFer runs in FP32, without mixed precision, \texttt{torch.compile}, or custom kernels; its $t_\mathrm{infer}$ includes TripoSR's internal image preprocessing (resizing to $512{\times}512$ and normalization) but not reading the image from disk. We do not run a separate warm-up pass; the median makes the result robust to the first call's one-time overhead. SDFer's $t_{\mathrm{total}}$ is $0.116$\,s: $0.115$\,s to build the triplane and about $1$\,ms to answer all $32{,}768$ queries. 

Fus3D outputs a $64^3$ SDF grid, and its $t_{\mathrm{infer}}$ covers the forward pass from image(s) to that grid. Because the grid can be sampled directly at negligible cost, its $t_{\mathrm{total}}$ equals its $t_{\mathrm{infer}}$. For accuracy, we score the marching-cubes mesh that Fus3D saves at inference.
\subsection{Baselines}
\label{sec:baselines}

We compare against single-image feed-forward models, a multi-view feed-forward SDF model, and per-scene optimizers. Every baseline that outputs a mesh is scored through the same pipeline: we take the exact distance from each query point to its mesh, as in Section~\ref{sec:data}.

TripoSR + TSDF runs the standard TripoSR pipeline and extracts a mesh from its NeRF density at the default threshold. Because it shares SDFer's backbone architecture, it is the closest rendering-supervised counterpart to SDFer, although it still differs in backbone weights, decoder, and input (Section~\ref{sec:main}). TRELLIS and SAM~3D are run from the single input view.

Fus3D is trained on 2 to 8 views, so we run it both from the single input view on all 50 objects and with 24 views spread over the sphere. The 24-view run appears in the multi-view comparison (Table~\ref{tab:gso50_multi}), where every row is restricted to the same 10-object subset.

Neuralangelo, Geo-Neus, and DiGS are run at two budgets: 2k iterations from one view on all 50 objects, and 10k iterations from 1 and 48 views on the 10-object subset. Their published schedules (500k, 300k, and 10k iterations respectively) are far longer than our use case allows, so we rescale each schedule to the budget, making every run a complete schedule rather than an early checkpoint of a longer one. DiGS fits point clouds rather than images, so it receives the ground-truth depth of the same views, which is strictly more information than any RGB method receives. From one view, Geo-Neus's multi-view photometric term has no second view to compare against, so it reduces to NeuS.

\subsection{Results}
\label{sec:main}
\begin{table*}[t]
\centering
\caption{Reconstruction accuracy on 50 Google Scanned Objects~\cite{downs2022gso} (the first 50 of a seed-42 shuffle); no GSO object is in SDFer's training set. For optimization methods at 10k iterations, a 10-object subset was reconstructed. MSE$_{\pm0.1}$ is in units of $10^{-4}$ and Chamfer-$L_2$ in units of $10^{-3}$. Times are median seconds per object with each method running alone on an idle GPU (Section~\ref{sec:protocol}). Each method receives the same view of each object, rendered and preprocessed in the form it was trained on (Section~\ref{sec:protocol}); DiGS receives that view's ground-truth depth. \textbf{Bold} marks the best feed-forward value in each row, and \underline{underline} marks the second best.}
\label{tab:gso50_single}
\resizebox{\textwidth}{!}{%
\begin{tabular}{lccccccccccc}
\toprule
& \multicolumn{4}{c}{\textit{Feed-forward}} & \multicolumn{6}{c}{\textit{Per-scene optimization}} & \\
\cmidrule(lr){2-5}\cmidrule(lr){6-11}
& TripoSR & & SAM 3D & & \multicolumn{2}{c}{} & \multicolumn{2}{c}{} & \multicolumn{2}{c}{} & \textbf{SDFer} \\
Metric & + TSDF & TRELLIS & Objects & Fus3D & \multicolumn{2}{c}{DiGS} & \multicolumn{2}{c}{Geo-Neus} & \multicolumn{2}{c}{Neuralangelo} & \textbf{(ours)} \\
\cmidrule(lr){6-7}\cmidrule(lr){8-9}\cmidrule(lr){10-11}
\midrule
Iters & --- & --- & --- & --- & 2k & 10k & 2k & 10k & 2k & 10k & --- \\
\midrule
MSE$_{\pm0.1}$ ($10^{-4}$) $\downarrow$ & 6.93 & 8.40 & 7.42 & \underline{6.68} & 9.28 & 12.81 & 76.67 & 43.71 & 49.87 & 67.18 & \textbf{0.97} \\
Chamfer-L$_2$ ($10^{-3}$) $\downarrow$ & 8.68 & 9.99 & 8.81 & \underline{5.70} & 18.89 & 30.88 & 44.53 & 42.72 & 14.80 & 15.65 & \textbf{1.42} \\
F@0.01 $\uparrow$ & 0.257 & \underline{0.335} & 0.327 & 0.259 & 0.466 & 0.481 & 0.087 & 0.104 & 0.141 & 0.107 & \textbf{0.550} \\
\midrule
$t_\text{infer}$ (s) & \textbf{0.09} & 2.80 & 4.16 & \underline{0.10} & 48.4 & 241.5 & 124.7 & 604.7 & 169.2 & 798.1 & 0.11 \\
$t_\text{total}$ (s) & 3.42 & 9.42 & 10.25 & \textbf{0.10} & 48.4 & 241.5 & 166.1 & 640.6 & 178.7 & 807.1 & \underline{0.12} \\
\bottomrule
\end{tabular}}
\end{table*}

\begin{table}[t]
\centering
\caption{Multi-view reference on a 10-object subset of the 50 Google Scanned Objects~\cite{downs2022gso}; same protocol as Table~\ref{tab:gso50_single}. 
\textbf{Bold} marks the best value in each row over all methods, and \underline{underline} marks the second best.}
\label{tab:gso50_multi}
\resizebox{\columnwidth}{!}{%
\begin{tabular}{lccccc}
\toprule
& \textit{Feed-forward} & \multicolumn{3}{c}{\textit{Per-scene optimization}} & \textit{Single-view} \\
\cmidrule(lr){3-5}
Metric & Fus3D & DiGS & \makecell{Geo-\\Neus} & \makecell{Neural-\\angelo} & \makecell{\textbf{SDFer}\\\textbf{(ours)}} \\\midrule
Views & 24 & 48 (depth) & 48 & 48 & 1 \\
Iters & --- & 10k & 10k & 10k & --- \\
$N$ & 10 & 10 & 10 & 10 & 10 \\
\midrule
MSE $\downarrow$ & 4.44 & \underline{0.53} & 67.45 & 2.97 & \textbf{0.49} \\
Chamfer $\downarrow$ & 3.76 & \textbf{0.11} & 2.61 & 1.13 & \underline{0.48} \\
F@0.01 $\uparrow$ & 0.585 & \textbf{0.988} & \underline{0.737} & 0.634 & 0.640 \\
\midrule
$t_\text{infer}$ (s) & \underline{0.84} & 242.7 & 607.5 & 806.9 & \textbf{0.11} \\
$t_\text{total}$ (s) & \underline{0.84} & 242.7 & 632.5 & 817.4 & \textbf{0.12} \\
\bottomrule
\end{tabular}}
\end{table}

Table~\ref{tab:gso50_single} compares SDFer with single-view baselines on GSO. From one untextured image, SDFer produces the most accurate meshes of all methods, including the per-scene optimizers at both iteration budgets, so it reconstructs these unseen objects more accurately than every single-view method we evaluate.

Table~\ref{tab:gso50_multi} is a dense-view reference. On its 10-object subset, SDFer's surface reconstruction accuracy is comparable to multi-view methods which are given strictly more information, and exceeds all methods on time.

\textbf{Comparison with TripoSR.} TripoSR + TSDF uses the same backbone architecture and the same marching-cubes step as SDFer, but differs in several ways at once: SDFer is supervised with signed distances rather than renderings, its backbone is LoRA-adapted, its decoder is our SDF head, and it sees an untextured image, while TripoSR receives a textured, in-distribution render of the same view. Together, these differences raise F-score from $0.257$ to $0.550$, lower the clamped MSE about sevenfold (from $6.93 \times10^{-4}$ to $0.97 \times10^{-4}$), and lower mean Chamfer distance about sixfold (from $8.68 \times10^{-3}$ to $1.42 \times10^{-3}$). The ablation (Section~\ref{sec:ablation}) separates part of this gain: with the backbone frozen, our head and loss alone reach about half of the full model's F-score on held-out Objaverse objects, so most of the gain requires adapting the backbone under distance supervision, not only replacing its decoder.

\begin{figure*}[h!t]
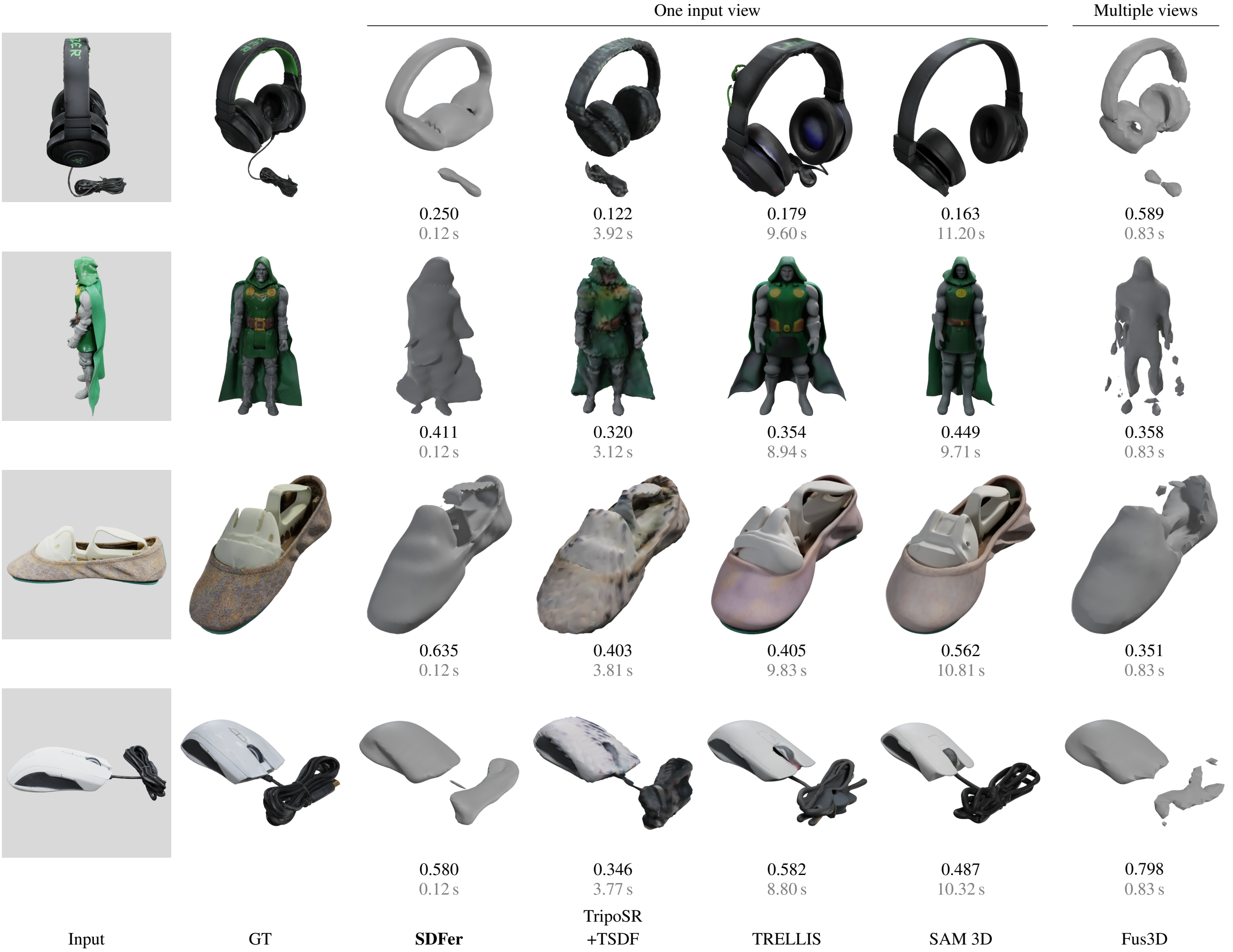

\centering
\newif\ifqcolor
\qcolortrue   
\setlength{\tabcolsep}{1pt}
\renewcommand{\arraystretch}{0.6}
\newlength{\qw}\setlength{\qw}{\dimexpr(\textwidth-20pt)/7\relax}
\newcommand{\qdir}{figures/baselines_gso_v2}
\newcommand{\qimg}[3]{\if\relax\detokenize{#2}\relax
  \includegraphics[width=\qw]{\qdir/#1/renders/#1_#3.png}\else
  \includegraphics[width=\qw]{\qdir/#1/renders/#1_#2_#3.png}\fi}
\newcommand{\qimgc}[3]{\ifqcolor\qimg{#1}{#2}{#3_color}\else\qimg{#1}{#2}{#3}\fi}
\newcommand{\qin}[1]{\ifqcolor
  \includegraphics[width=\qw]{\qdir/#1/input_image_color.png}\else
  \includegraphics[width=\qw]{\qdir/#1/input_image.png}\fi}
\newcommand{\fs}[3][]{\shortstack{\scriptsize #2\\\scriptsize\textcolor{gray}{#3\,s#1}}}
\newcommand{\qrow}[2]{%
  \qin{#1} & \qimgc{#1}{#2}{gt} &
  \qimg{#1}{#2}{sdfer_v0.7_ep0030} & \qimgc{#1}{#2}{triposr_tsdf} &
  \qimgc{#1}{#2}{trellis} & \qimgc{#1}{#2}{sam3d} &
  \qimg{#1}{#2}{fus3d_native} \\}
\begin{tabular}{cc@{\hspace{4pt}}cccc@{\hspace{6pt}}c}
& & \multicolumn{4}{c}{\scriptsize One input view} & \multicolumn{1}{c}{\scriptsize Multiple views} \\
\cmidrule(lr){3-6}\cmidrule(lr){7-7}
\qrow{10_Razer_Kraken_Pro_headset_Full_size_Black}{az45_el30}
& & \fs{0.250}{0.12} & \fs{0.122}{3.92} & \fs{0.179}{9.60} & \fs{0.163}{11.20} & \fs{0.589}{0.83} \\[3pt]
\qrow{44_Marvel_Avengers_Titan_Hero_Series_Doctor_Doom}{az-90_el20}
& & \fs{0.411}{0.12} & \fs{0.320}{3.12} & \fs{0.354}{8.94} & \fs{0.449}{9.71} & \fs{0.358}{0.83} \\[3pt]
\qrow{30_Lovestruck_Tieks_Glittery_Rose_Gold_Italian_Leather_Ballet_Flats}{az-65_el30}
& & \fs{0.635}{0.12} & \fs{0.403}{3.81} & \fs{0.405}{9.83} & \fs{0.562}{10.81} & \fs{0.351}{0.83} \\[3pt]
\qrow{25_Razer_Taipan_White_Ambidextrous_Gaming_Mouse}{az45_el30}
& & \fs{0.580}{0.12} & \fs{0.346}{3.77} & \fs{0.582}{8.80} & \fs{0.487}{10.32} & \fs{0.798}{0.83} \\[4pt]
\scriptsize Input & \scriptsize GT &
\scriptsize\textbf{SDFer} & \scriptsize\shortstack{TripoSR\\+TSDF} & \scriptsize TRELLIS &
\scriptsize SAM~3D &
\scriptsize Fus3D \\
\end{tabular}

\caption{Reconstructions of four GSO objects from the 10-object subset of Tables~\ref{tab:gso50_single} and~\ref{tab:gso50_multi} (top to bottom: Razer Kraken Pro headset, Doctor Doom action figure, Tieks ballet flat, Razer Taipan mouse), chosen to show the strengths and weaknesses of SDFer and of each feed-forward baseline. Methods on the left receive one input view, each in the form described in Section~\ref{sec:protocol}.\ifqcolor{} The Input column shows the textured view given to the image-based baselines; SDFer receives an untextured grey render of the same view.\else{} The Input column shows SDFer's untextured input; the image-based baselines receive a textured render of the same view.\fi{} Fus3D, on the right, receives multiple views. The ground truth is the original scan. 
\ifqcolor{} Methods shown without color do not extract color in the model.\fi{} Under each image, the top number is the per-object F-score at $\tau = 0.01$ and the gray number is the reconstruction time $t_\text{total}$ in seconds.}
\label{fig:qual}
\end{figure*}

\textbf{Single-image generators.} TRELLIS and SAM~3D Objects produce clean, plausible meshes (as we show in Figure~\ref{fig:qual}) but reach F-scores of only $0.335$ and $0.327$. Their mean Chamfer distances ($9.99$ and $8.81\times10^{-3}$) are several times their medians ($1.34\times10^{-3}$ and $1.27\times10^{-3}$), indicating their susceptibility to outliers.

\textbf{Fus3D.} Given one view, Fus3D reaches $0.259$ F. With 24 views spread over the sphere, it reaches $0.585$ F mean and $0.712$ median on the 10-object subset (Table~\ref{tab:gso50_multi}). 
Fus3D likely scores very low compared to its own reporting because it is designed for multi-view input, so a single view is outside its intended use. It is nonetheless the closest feed-forward SDF model in terms of intent and use-case; Table \ref{tab:gso50_multi} demonstrates their performance in a multi-view context.

\textbf{Per-scene optimizers.} From one view, no optimizer reaches SDFer at either budget; the best is DiGS, at $0.481$ F after 10k iterations on a single ground-truth depth map ($0.466$ at 2k). Neuralangelo and Geo-Neus both perform poorly when restricted to a single input, which is expected given their rendering formulation.

DiGS fits to 48 ground-truth depth maps for 10k iterations, which naturally makes it very accurate: the depth maps cover nearly the whole surface, and it reaches $0.988$ F, and $0.11\times10^{-3}$ mean Chamfer distance. Its clamped MSE ($0.53$) is still slightly above SDFer's ($0.49$). Matching or exceeding SDFer's surface accuracy requires 48 posed views, or 48 ground-truth depth maps, and about 4 to 14 minutes of fitting per object, against one image and $0.12$\,s for SDFer.

\textbf{Time to a queryable SDF.} SDFer returns distances at all $32{,}768$ query points in $0.116$\,s. TripoSR's forward pass is slightly faster ($0.09$\,s), but converting its mesh into distances brings its total to $3.42$\,s, almost $30\times$ SDFer's. TRELLIS and SAM~3D spend $6.6$\,s and $6.1$\,s on that conversion alone, for totals of $9.42$\,s and $10.25$\,s.
Fus3D's $0.10$\,s is the only faster total, but from one view its F-score is under half of SDFer's ($0.259$ vs.\ $0.550$). The per-scene optimizers take from $48$\,s (DiGS, 2k iterations) to $817$\,s (Neuralangelo, 48 views, 10k iterations), which is not competitive with feedforward methods.

\subsection{Ablation}
\label{sec:ablation}

\begin{table}[t]
\centering
\caption{Ablation of SDFer training components on 100 held-out Objaverse objects.
The full model is the loss of Eq.~\ref{eq:loss}; ``w/o'' rows remove individual features, the 50/50 row replaces the query-point distribution with one that is half inside and half outside the surface, and ``+'' rows add features that reflect common practices in the field, none of which improves F-score or Chamfer distance. Every variant trains from scratch on 8{,}000 objects (64{,}000 rendered views) for 50 epochs, one run each. ``w/o TSDF clamping'' regresses the raw SDF with the eikonal loss still restricted to $|s| < \delta$; the row below also applies the eikonal loss at every query point. Sign accuracy is dominated by the $\sim$97\% of query points that lie outside; IoU and F-score are the informative metrics. MC$\emptyset$ = objects whose predicted zero level set was empty (excluded from Chamfer / F-score).
\textbf{Bold} marks the best value in each column, and \underline{underline} marks the second best.}
\label{tab:ablation}
\resizebox{\columnwidth}{!}{%
\begin{tabular}{lcccccc}
\toprule
\textbf{Variant} & \textbf{MSE} & \textbf{sign} & \textbf{Chamfer-} & \textbf{F@0.01} & \textbf{IoU} & \textbf{MC}$\emptyset$ \\
 & \textbf{(clamp)} & \textbf{acc} & $L_2$ & & \textbf{(sign)} & \\
 & ($10^{-4}$) & (\%) & ($10^{-3}$) & & (\%) & \\
\midrule
w/o TSDF clamping & 1.46 & 95.4 & 2.70 & 0.499 & 20.3 & 0 \\
w/o TSDF clamping, eikonal on all points & 1.38 & 96.0 & 3.20 & 0.500 & 20.1 & 0 \\
w/o eikonal loss & \textbf{1.26} & \textbf{97.3} & 32.84 & 0.321 & 15.8 & 8 \\
w/o normal loss & 1.37 & \underline{97.1} & 13.93 & 0.309 & 11.5 & 0 \\
w/o near-surface sampling & 1.70 & 94.9 & 5.08 & 0.507 & 22.0 & 0 \\
w/o LoRA fine-tuning & 2.23 & 95.8 & 8.11 & 0.264 & 10.3 & 0 \\
50/50 inside/outside sampling & \underline{1.27} & 94.9 & \underline{2.33} & 0.549 & \underline{23.7} & 0 \\
+ surface weighting & 2.10 & 96.4 & 6.53 & \underline{0.559} & \textbf{23.8} & 0 \\
+ sign-BCE (balanced, band-clamped) & 11.56 & 96.4 & 55.67 & 0.119 & 9.6 & 6 \\
+ sign-BCE + surface weighting & 6.57 & 96.3 & 55.75 & 0.142 & 10.2 & 7 \\
\midrule
\textbf{SDFer (full)} & 1.30 & 96.0 & \textbf{2.32} & \textbf{0.563} & 23.6 & 0 \\
\bottomrule
\end{tabular}%
}
\end{table}

We ablate SDFer's training components to measure the impact of various features.
For example, the \emph{w/o near-surface sampling} row uses a dataset whose query points were redrawn with the near-surface fraction set to zero, so its evaluation points are identical to every other row's, while the \emph{w/o LoRA fine-tuning} row keeps the adapters injected at zero, so its checkpoints have the same layout, but freezes everything in TripoSR. The study trains on 8{,}000 Objaverse objects and evaluates on held-out Objaverse objects, so its absolute numbers are not comparable to Table~\ref{tab:gso50_single}; we compare rows only with each other.

Freezing TripoSR and training only the head harms the model the most of any removed component, halving F-score, and the frozen variant does not improve with training. Unlike our TripoSR + TSDF baseline, this row already decodes the triplanes with our distance-supervised head, so we conclude that being able to modify what the Triplanes store helps immensely. The normal and Eikonal losses are nearly as important: without either, F-score falls by over 40\% and Chamfer distance is 6--14$\times$ worse. Without the Eikonal loss, eight meshes are empty, yet this row has the best clamped MSE and sign accuracy in the table, so neither metric reflects the reconstructed surface. Removing near-surface sampling or the $\pm0.1$ truncation each costs about six F-score points. For truncation, the cost is the same whether or not the Eikonal term is also applied at every point, so the truncated target itself accounts for the difference: without the band, capacity goes to far-field distances that marching cubes never uses. Drawing training points half inside and half outside the surface leaves every surface metric within run-to-run variation but lowers sign accuracy, since aggregate sign accuracy rewards predicting ``outside'' on a mostly-exterior evaluation set; we keep the original distribution.

\textbf{Surface weighting:} We test adding surface weighting, using the weight function proposed by prior methods \cite{davies2020effectiveness}, applied as per-point loss weight. Adding $\exp(-|s|/\sigma)$ weighting does not improve any surface metric: F-score is slightly lower (0.559 vs.\ 0.563), and mean Chamfer distance nearly triples (6.53 vs.\ 2.32). With the Eikonal and normal terms already concentrating gradient near the surface, we believe the weighting double-counts the near-surface points and underweights the rest of the volume. Thus, we choose not to include it in the final loss.

\textbf{Sign BCE:} Motivated by prior methods \cite{erler2020points2surf, zhong2023shine, pan2024pin, wu2024direct3d}, we add a balanced, band-clamped BCE. It is the most harmful change in the study: F-score stays below 0.16 throughout training, ending at 0.119, and several meshes are empty; adding surface weighting on top does not recover it.

\subsection{Qualitative}

Figure~\ref{fig:qual} shows four GSO objects from the 50-object subset of Tables~\ref{tab:gso50_single} and~\ref{tab:gso50_multi}. They were chosen to show the strengths and weaknesses of SDFer and of each baseline rather than as typical results: SDFer is the best single-view method (indicated by F-score) on the headset ($0.250$) and the ballet flat ($0.635$), TRELLIS matches it on the mouse ($0.582$ vs.\ $0.580$), and SAM~3D beats it on the action figure ($0.449$ vs.\ $0.411$). 
The baselines fail in characteristic ways. TripoSR + TSDF recovers each object's silhouette but fills or roughens the volume behind it, incorrectly merging separate parts. TRELLIS produces sharp detail but adds or rearranges structure that the object does not have. SAM~3D generates complete, clean objects, but its proportions and dimensions often do not align with the ground truth. Fus3D with 24 views is inconsistent: it recovers the mouse ($0.798$) but scores below SDFer's single-view result on the action figure and the ballet flat ($0.358$ and $0.351$). With 48 views and 10k iterations, the per-scene optimizers recover most of each object; however, Geo-Neus fails on the headset ($0.065$).

SDFer's failures are local rather than global. It recovers each object's overall shape and proportions, including extents hidden in the input view; however, it smooths away fine surface structure and loses thin parts such as cables, and fills the gap between parts that overlap in the input view, merging them into one surface. These failures are most visible on the headset and the action figure, the two objects in the figure on which SDFer scores low ($0.250$ and $0.411$).
\section{Limitations \& Conclusion}
We took a fast single-image reconstruction model that was trained to reproduce pixels and instead have it output signed distance. 
Currently, SDFer is limited by its input data and its output into generalist robotics. 
SDFer is single-image and object-centric, and also does not have a notion of scale. 
The output is in the input camera's frame with the object normalized to unit extent. 
In addition, detail is bounded by the triplane. 
A $64{\times}64$ plane with a bilinear read cannot represent structure much finer than a cell, and the MLP can only interpolate within it. 
Thus, thin parts and small features are where SDFer performs poorly.

Finally, SDFer is evaluated on untextured renders on a grey background, matching its training data, at one fixed view. 
We have not tested it on textured renders, real photographs, cluttered backgrounds, or across elevation, nor do we make a claim about how it does there.


{\small
\bibliographystyle{ieeenat_fullname}
\bibliography{references}
}

\end{document}